\ifdefined\XeTeXversion\else\ifdefined\pdfoutput\pdfoutput=1\fi\fi
\documentclass[11pt]{article}

\usepackage[letterpaper,margin=1in,headheight=14pt]{geometry}
\usepackage{iftex}
\usepackage[T1]{fontenc}
\usepackage{baskervillef}
\usepackage[baskervillef,vvarbb]{newtxmath}
\usepackage[type1,scale=0.92]{sourcesanspro}  
\usepackage[varqu,varl,scaled=0.92]{zi4}
\usepackage[expansion=false]{microtype}  
\usepackage{xcolor}
\usepackage{graphicx}
\usepackage{amsmath}
\usepackage{booktabs}
\usepackage{xspace}
\usepackage{pifont}
\usepackage{enumitem}
\usepackage{titlesec}
\usepackage{fancyhdr}
\usepackage{caption}
\usepackage{subcaption}
\usepackage{placeins}
\usepackage[most]{tcolorbox}
\usepackage{tikz}
\usetikzlibrary{arrows.meta,calc,positioning}
\usepackage{pgfplots}
\pgfplotsset{compat=1.17}
\usepackage[numbers,sort&compress]{natbib}
\usepackage{xurl}
\usepackage[hidelinks]{hyperref}
\usepackage[capitalise,nameinlink]{cleveref}

\definecolor{cleo}{HTML}{703548}      
\definecolor{cleodark}{HTML}{4F1D2C}  
\definecolor{ink}{HTML}{1B1B1B}
\definecolor{muted}{HTML}{5C5048}
\definecolor{paper}{HTML}{F7F2EA}
\definecolor{rule}{HTML}{E4DCD0}
\definecolor{simc}{HTML}{196C70}      
\definecolor{realc}{HTML}{A84425}     
\definecolor{refc}{HTML}{68635A}      
\definecolor{amber}{HTML}{D99C00}
\definecolor{amberdark}{HTML}{A96E00}
\definecolor{amberlight}{HTML}{EDB53F}
\definecolor{simfill}{HTML}{FFF5DA}
\definecolor{navy}{HTML}{062773}

\hypersetup{
  colorlinks=true, linkcolor=cleo, citecolor=cleo, urlcolor=cleo,
  pdftitle={Cl\'eo: From Robot-Use To Robot-Dev Agents},
  pdfauthor={Junyi Zhang, Wenli Xiao, Zihan Wang, Jiaxin Ge, Chuyao Fu, Haozhe Jiang, Ken Zheng, Shaofeng Yin, Xiuyu Li, Pieter Abbeel, Guanya Shi, Trevor Darrell, Angjoo Kanazawa, Haiwen Feng},
}

\titleformat{\section}{\sffamily\Large\bfseries\color{cleodark}}{\thesection}{0.75em}{}
\titleformat{\subsection}{\sffamily\large\bfseries\color{cleodark}}{\thesubsection}{0.7em}{}
\titleformat{\paragraph}[runin]{\normalfont\bfseries\color{cleo}}{}{0pt}{}[.]
\titlespacing*{\section}{0pt}{2.2ex plus .6ex minus .2ex}{1.1ex}
\titlespacing*{\subsection}{0pt}{1.8ex plus .5ex minus .2ex}{0.8ex}
\titlespacing*{\paragraph}{0pt}{1.2ex plus .4ex minus .2ex}{0.6em}

\fancypagestyle{plain}{\fancyhf{}%
  \fancyfoot[C]{\sffamily\footnotesize\color{muted}\thepage}}

\newcommand{\cleo}{\mbox{Cl\'e{\color{cleo}\itshape o}}\xspace}
\newcommand{\pizf}{\ensuremath{\pi_{0.5}}\xspace}
\newcommand{\blogurl}{https://cleo.blog/}
\newcommand{\playicon}{\tikz[baseline=-0.55ex]{\fill[cleo] (0,0) circle (0.62ex); \fill[white] (-0.2ex,-0.32ex) -- (-0.2ex,0.32ex) -- (0.34ex,0) -- cycle;}}
\newcommand{\playiconw}{\tikz[baseline=-0.55ex]{\fill[white,rounded corners=0.12ex] (0,-0.5ex) -- (0,0.5ex) -- (0.85ex,0) -- cycle;}}
\newcommand{\blogbadge}{\href{\blogurl}{\tikz[baseline=(b.base)]\node[fill=cleo,text=white,rounded corners=3pt,
  inner xsep=6pt,inner ysep=3pt,font=\sffamily\bfseries](b){\playiconw\ cleo.blog};}}
\newcommand{\vid}[1]{\href{https://cleo.blog/\##1}{\playicon\,\textsf{video}}}
\newcommand{\demorow}[3]{%
  \begin{subfigure}{\linewidth}%
    \includegraphics[width=\linewidth]{figures/demos/#1.jpg}%
    \caption[#2]{#2\hfill\vid{#3}}%
  \end{subfigure}}
\newcommand{\demogap}{\par\vspace{7pt}}
\newcommand{\serieslabel}[1]{{\sffamily\footnotesize\bfseries\color{cleodark}#1}\par\vspace{3pt}}

\newcommand{\wh}[4]{%
  \draw[#1,line width=.6pt,{Bar[width=3.6pt]}-{Bar[width=3.6pt]}] (axis cs:#2,#3) -- (axis cs:#2,#4);}

\pgfplotsset{
  cleochart/.style={
    width=\linewidth, height=5.4cm,
    axis lines=left, axis line style={draw=black!55, line width=.5pt},
    tick style={draw=black!55}, tick align=outside, major tick length=2.5pt,
    ymajorgrids, grid style={draw=black!10},
    tick label style={font=\scriptsize\sffamily},
    label style={font=\scriptsize\sffamily},
    legend style={draw=none, fill=white, fill opacity=.85, text opacity=1, font=\scriptsize\sffamily,
      at={(0.98,0.03)}, anchor=south east, row sep=-1pt},
    legend cell align=left, legend columns=1,
  },
  pct/.style={ymin=0, ymax=104, ytick={0,25,50,75,100}, yticklabels={0\%,25\%,50\%,75\%,100\%},
    ylabel={Success rate}},
}

\newcommand{\agenticon}{%
  \draw[rounded corners=6.5pt] (13,23) rectangle (67,67);
  \draw (40,23) -- (40,12) (5,39) -- (5,51) (75,39) -- (75,51);
  \draw (32,54) .. controls (40,61) .. (48,54);
  \draw (40,7) circle (4.2);
  \fill (30,43) circle (1.7) (50,43) circle (1.7);}
\newcommand{\codeicon}{%
  \draw[rounded corners=4pt] (6,9) rectangle (74,67);
  \draw (6,25) -- (74,25) (30,35) -- (20,44) -- (30,53) (50,35) -- (60,44) -- (50,53) (44,32) -- (36,57);}
\newcommand{\armicon}{%
  \draw (9,69) -- (41,69) (17,69) -- (17,62) -- (33,62) -- (33,69) (25,62) -- (25,48) -- (40,25) -- (63,37) -- (63,47)
        (58,55) -- (58,47) -- (68,47) -- (68,55);
  \filldraw[fill=white] (40,25) circle (4);}
\newcommand{\chipicon}{%
  \draw[rounded corners=2.5pt] (21,19) rectangle (59,57);
  \draw (30,19) -- (30,10) (40,19) -- (40,10) (50,19) -- (50,10) (30,57) -- (30,66) (40,57) -- (40,66) (50,57) -- (50,66)
        (21,28) -- (12,28) (21,38) -- (12,38) (21,48) -- (12,48) (59,28) -- (68,28) (59,38) -- (68,38) (59,48) -- (68,48)
        (34,39) -- (38,43) -- (46,34);}
\newcommand{\icon}[3]{\begin{scope}[shift={#1},x=0.40pt,y=-0.40pt,shift={(-40,-38)},draw=#2,fill=#2,line width=1.15pt,line cap=round,line join=round]#3\end{scope}}

\begin{document}

\thispagestyle{plain}
\begin{center}
  {\sffamily\footnotesize\bfseries\color{cleo}TECHNICAL REPORT\par}
  \vspace{9pt}
  \includegraphics[width=1.65in]{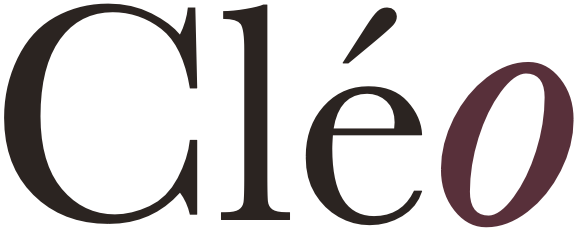}\par
  \vspace{8pt}
  {\fontsize{23}{28}\selectfont\color{ink}From Robot-Use To Robot-Dev Agents\par}
  \vspace{13pt}
  \newcommand{\au}[3]{\mbox{\href{#2}{\color{ink}#1}\textsuperscript{#3}}}
  \newcommand{\eqb}{\ding{71}}
  {\normalsize
  \au{Junyi Zhang}{https://www.junyi42.com/}{1,*},\quad
  \au{Wenli Xiao}{https://wenlixiao.com/}{2,*},\quad
  \au{Zihan Wang}{https://www.z1hanw.com/}{1,*},\quad
  \au{Jiaxin Ge}{https://gejiaxin.org/}{1,*},\quad
  \au{Chuyao Fu}{https://chuyaofu.github.io/}{1,\eqb},\\[3pt]
  \au{Haozhe Jiang}{https://astro-eric.github.io/}{1,\eqb},\quad
  \au{Ken Zheng}{https://kenzhengjk.github.io/}{1},\quad
  \au{Shaofeng Yin}{https://fugtemypt123.github.io/}{3},\quad
  \au{Xiuyu Li}{https://xiuyuli.com/}{3},\quad
  \au{Pieter Abbeel}{https://people.eecs.berkeley.edu/\~pabbeel/}{1},\\[3pt]
  \au{Guanya Shi}{https://www.gshi.me/}{2},\quad
  \au{Trevor Darrell}{https://people.eecs.berkeley.edu/\~trevor/}{1},\quad
  \au{Angjoo Kanazawa}{https://people.eecs.berkeley.edu/\~kanazawa/}{1,+},\quad
  \au{Haiwen Feng}{https://havenfeng.github.io/}{1,3,+}\par}
  \vspace{7pt}
  {\small\color{muted}
  \textsuperscript{1}UC~Berkeley\quad
  \textsuperscript{2}Carnegie~Mellon~University\quad
  \textsuperscript{3}Magenta~Labs, Impossible~Inc.\par
  \vspace{2pt}
  \textsuperscript{*,\,\eqb,\,+}Equal contribution.\par}
  \vspace{7pt}
  {\small\sffamily\color{muted}This report is a static version of our web page.
  We refer readers to the web page for all videos.\par
  \vspace{5pt}\blogbadge\par}
\end{center}
\vspace{4pt}

\begin{tcolorbox}[enhanced,colback=paper,colframe=cleo,boxrule=0pt,leftrule=2.5pt,arc=2pt,outer arc=2pt,
  left=10pt,right=10pt,top=7pt,bottom=7pt]
\textbf{TL;DR:} Robots should be fast and reactive. Existing robot-use agents are not. Robot-dev agents develop the
full-stack robot policy. We build \textbf{\cleo}, a robot-dev agent that makes robots fast, agile, reactive, precise, and
forceful, with \emph{zero} task-specific human demos.
\end{tcolorbox}

\vspace{6pt}
\noindent\begin{minipage}{\linewidth}
  \captionsetup{type=figure}
  \centering
  \begin{subfigure}{0.475\linewidth}
    \includegraphics[width=\linewidth]{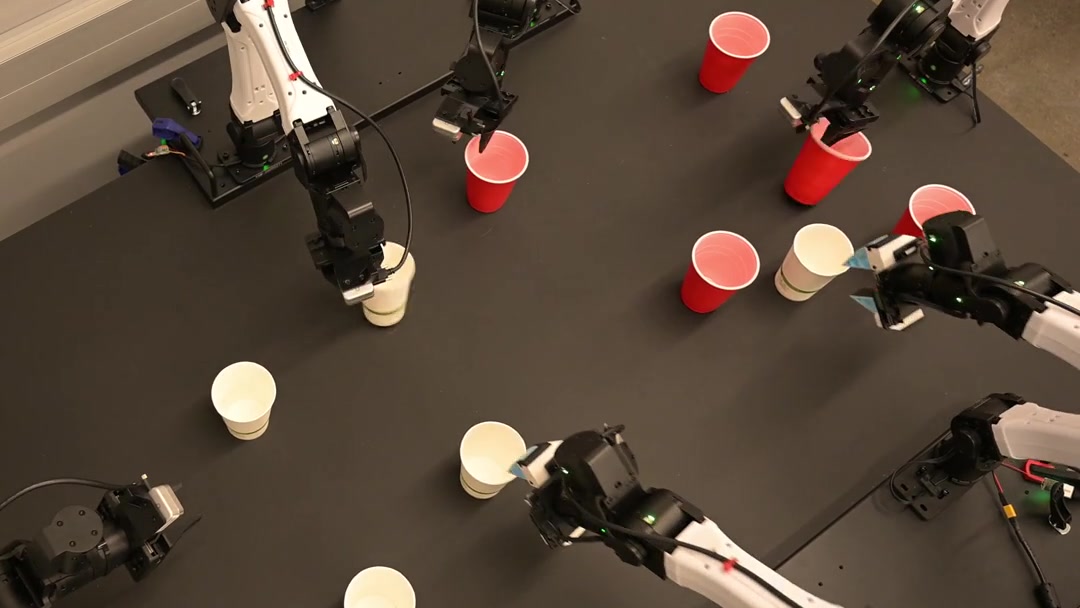}
    \caption[Six-arm cup sorting and stacking]{Six-arm cup sorting and stacking.\hfill\vid{six-arm}}
  \end{subfigure}\hfill
  \begin{subfigure}{0.475\linewidth}
    \includegraphics[width=\linewidth]{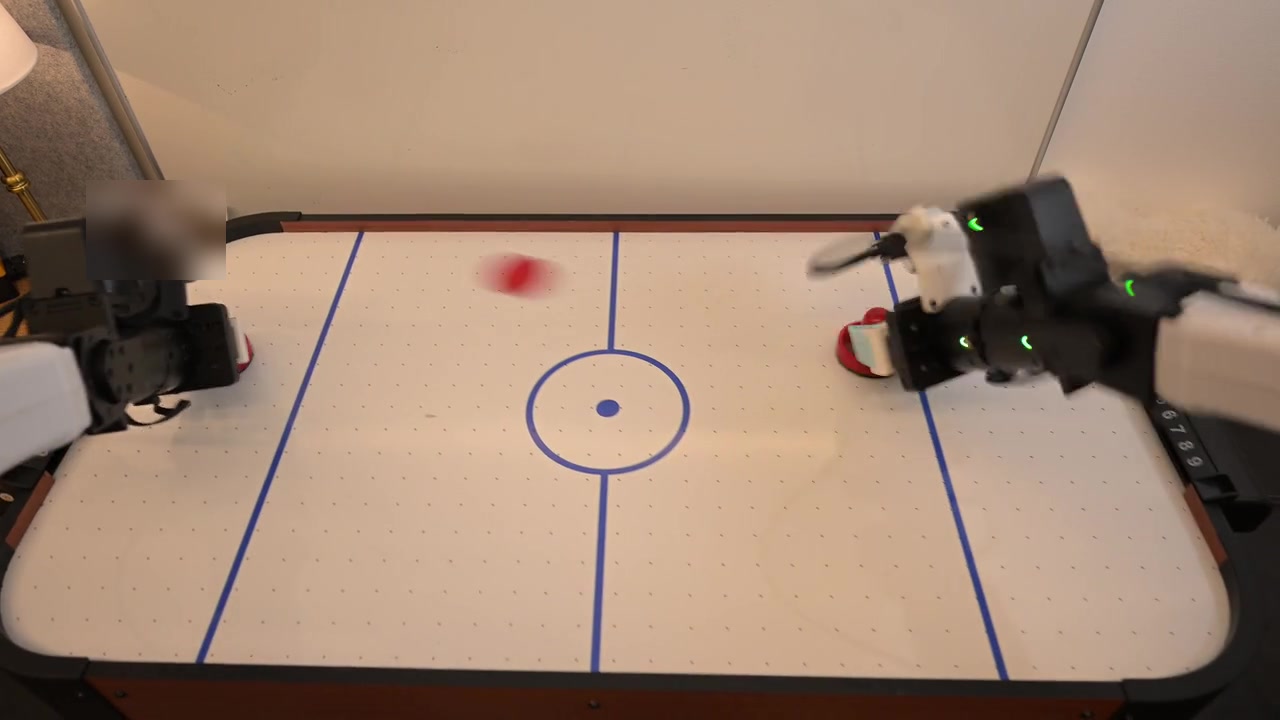}
    \caption[Air hockey]{Two robot arms rally in air hockey.\hfill\vid{reactive}}
  \end{subfigure}\par\vspace{5pt}
  \begin{subfigure}{0.475\linewidth}
    \includegraphics[width=\linewidth]{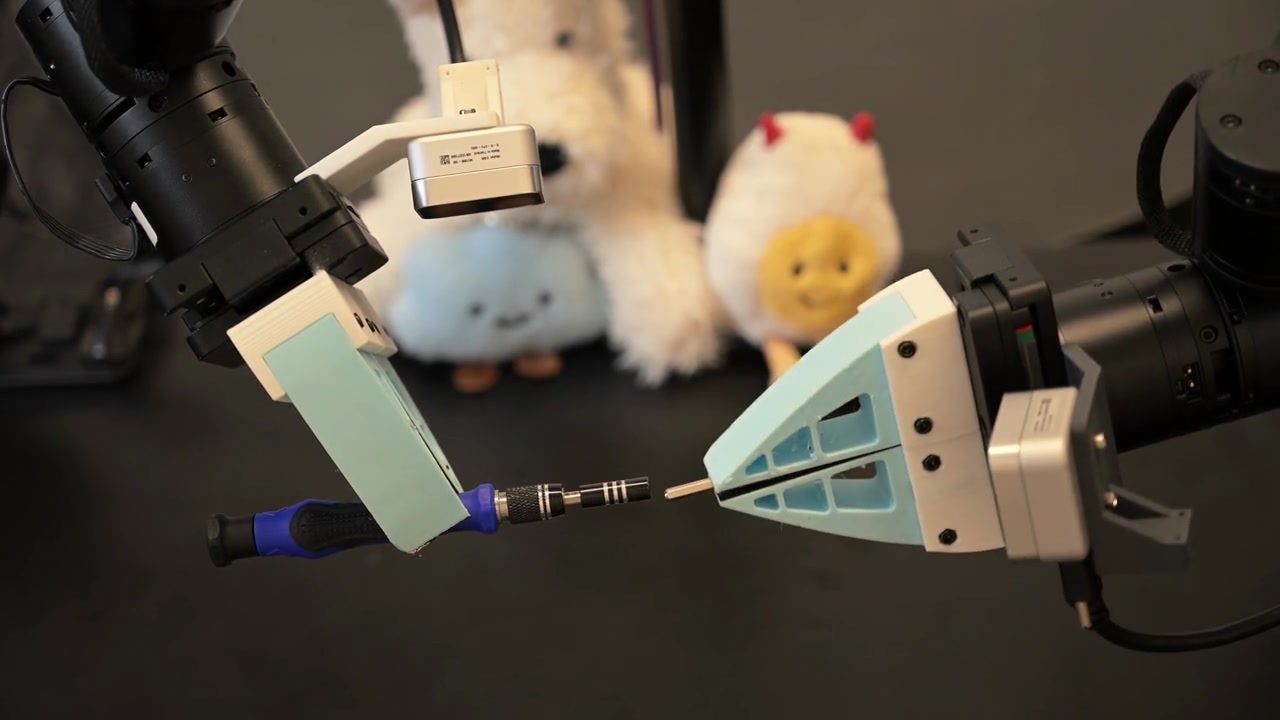}
    \caption[Pin insertion]{Aligning and inserting a pin.\hfill\vid{precision}}
  \end{subfigure}\hfill
  \begin{subfigure}{0.475\linewidth}
    \includegraphics[width=\linewidth]{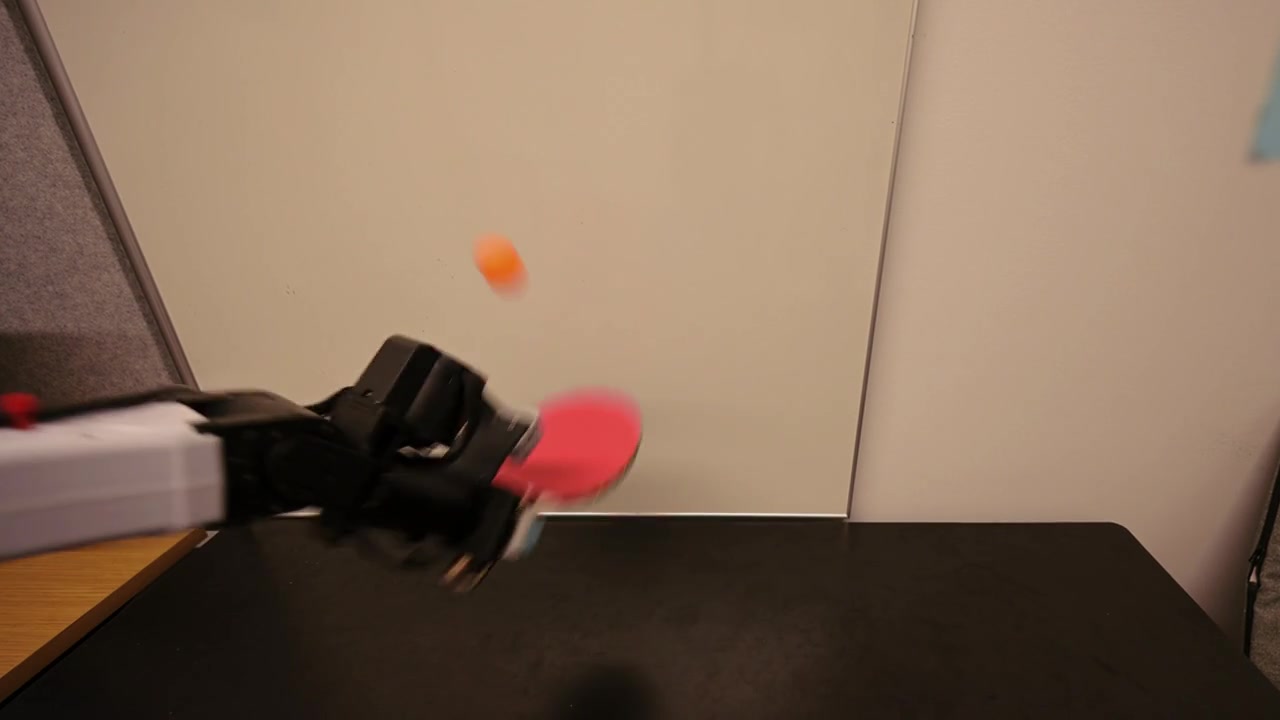}
    \caption[Ping-pong juggling]{Juggling a ping-pong ball.\hfill\vid{reactive}}
  \end{subfigure}
  \caption[Featured demonstrations]{Featured demonstrations from \cref{sec:results}. Every policy runs autonomously on
  the real robot at real-time (1$\times$) speed.}
  \label{fig:teaser}
\end{minipage}

\section{Introduction}
\label{sec:intro}

Robots operating in the real world require high-frequency control to respond to their surroundings in real time. Yet
existing robot-use agents rely on slow, deliberative System~2 reasoning, often at the expense of real-time
responsiveness. We believe agentic robotics should offer the same agility and precision as other robotic paradigms,
without sacrificing the benefits of reasoning.

We introduce \textbf{robot-dev agents}, which do full-stack robot development with \emph{zero} task-specific human
demos. Instead of operating the robot, the agent builds the environment, generates data in it, trains a policy, and
autonomously iterates this process to develop a policy that deploys in the real world. The agent reasons during
development, and the robot runs a fast policy in the real world. This enables both deliberative reasoning and real-time
responsiveness.

We build \cleo, a robot-dev agent. Its policies are fast, agile, reactive, precise, and forceful, across tasks from
reactive control and precision manipulation to multi-arm coordination (\cref{fig:teaser}).

\section{From Robot-Use to Robot-Dev}
\label{sec:idea}

\textbf{A robot-use agent directly operates the robot.} At run time, a frontier-model agent decides what the robot does next~\citep{isola2026robotuse}. It can issue
end-effector (EEF) commands directly, such as target gripper poses~\citep{robocurve2026astra}, or use code as policy,
i.e., write a control program, as in CaP-X~\citep{fu2026capx} and RATs~\citep{zhang2026rats}. A generated program can
execute a sequence of actions between agent calls. With either approach, execution on hardware will pause when the agent
needs to reason and revise its plan mid-task.

\begin{figure}[!htbp]
\centering
\resizebox{\linewidth}{!}{%
\begin{tikzpicture}[
  lab/.style={font=\footnotesize, text=ink, align=center, anchor=north, inner sep=1pt},
  ttl/.style={font=\large\bfseries, text=ink},
  flow/.style={-{Stealth[length=4.5pt]}, line width=.8pt},
  over/.style={font=\scriptsize\sffamily, inner sep=1.5pt, anchor=south, align=center},
]
  \node[ttl] at (2.9,1.75) {Robot-Use Agent};
  \icon{(0.7,0)}{amber}{\agenticon}
  \icon{(2.9,0)}{amber}{\codeicon}
  \icon{(5.1,0)}{amber}{\armicon}
  \node[font=\scriptsize\itshape, text=muted] at (0.7,0.92) {Reasoning\ldots};
  \draw[flow, amber] (1.35,0) -- (2.2,0);
  \draw[flow, amber] (3.6,0) -- (4.45,0);
  \node[lab] at (0.7,-0.72) {Frontier\\agent};
  \node[lab] at (2.9,-0.72) {Actions or\\code};
  \node[lab] at (5.1,-0.72) {Robot};
  \draw[amber, line width=.8pt, dash pattern=on 1.2pt off 1.6pt, rounded corners=4pt, -{Stealth[length=4.5pt]}]
    (5.1,-1.25) -- (5.1,-1.95) -- (0.7,-1.95) -- (0.7,-1.5);
  \draw[rule, line width=.6pt] (6.35,-2.2) -- (6.35,2.0);
  \node[ttl] at (11.85,1.75) {Robot-Dev Agent};
  \icon{(7.35,0)}{amber}{\agenticon}
  \node[lab] at (7.35,-0.72) {Frontier\\agent};
  \draw[flow, amber] (8.0,0) -- node[over, text=amberdark, above]{Build} (9.05,0);
  \begin{scope}[shift={(10.45,0.05)},x=0.30pt,y=-0.30pt,shift={(-116,-120)},line cap=round,line join=round]
    \draw[amberlight, opacity=.55] (130,111) circle (109);
    \draw[amberlight, opacity=.8] (123,115) circle (109);
    \filldraw[fill=simfill, draw=amber, line width=.9pt] (116,120) circle (109);
    \draw[amber, line width=.8pt, -{Stealth[length=3.5pt]}] (101,96) -- (82,117);
    \draw[amber, line width=.8pt, -{Stealth[length=3.5pt]}] (105,144) -- (137,144);
    \draw[amber, line width=.8pt, -{Stealth[length=3.5pt]}] (152,120) -- (132,97);
    \begin{scope}[shift={(87,43)},scale=.72,draw=amber,line width=1.0pt]\codeicon\end{scope}
    \begin{scope}[shift={(39,106)},scale=.82,draw=amber,line width=1.0pt]\armicon\end{scope}
    \begin{scope}[draw=amber,line width=.9pt]
      \draw[rounded corners=1.5pt] (144,126) rectangle (184,161);
      \draw (151,133) rectangle (161,143);
      \draw (173,149) circle (4.5);
    \end{scope}
    \node[font=\scriptsize\sffamily\bfseries, text=muted] at (116,30) {Code};
    \node[font=\scriptsize\sffamily\bfseries, text=muted] at (70,184) {Robot};
    \node[font=\scriptsize\sffamily\bfseries, text=muted] at (159,184) {Sim Env};
  \end{scope}
  \node[lab] at (10.45,-1.32) {Robot-dev\\stack};
  \draw[flow, amber] (11.85,0) -- node[over, text=amberdark, above]{Train} (12.85,0);
  \icon{(13.55,0)}{navy}{\chipicon}
  \draw[flow, navy] (14.2,0) -- node[over, text=navy, above]{Fast\\actions} (15.15,0);
  \icon{(15.8,0)}{navy}{\armicon}
  \node[lab, font=\footnotesize\bfseries] at (13.55,-0.72) {Real-time\\policy};
  \node[lab, font=\footnotesize\bfseries] at (15.8,-0.72) {Robot};
  \draw[navy, line width=.8pt, rounded corners=4pt, -{Stealth[length=4.5pt]}]
    (15.8,-1.25) -- (15.8,-1.95) -- (13.55,-1.95) -- (13.55,-1.5);
\end{tikzpicture}}
\caption{A robot-use agent (left) controls the robot directly through actions or code. A robot-dev agent (right) builds a
robot-dev stack to generate demonstrations in simulation. A policy trained on those demonstrations reads the robot's
observations and sends actions in real time.}
\label{fig:use-vs-dev}
\end{figure}
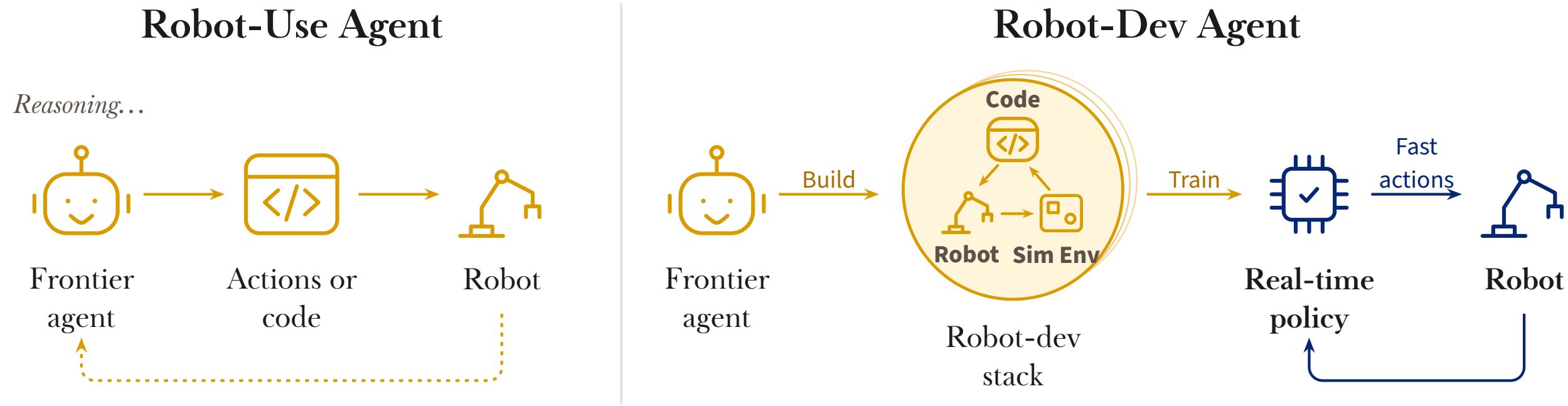

\textbf{A robot-dev agent builds the dev stack, from the simulation environment to the policy that operates the robot.}
The agent stays out of the control loop when that policy runs. During development, it can still act as a robot-use
agent, but in simulation. Training amortizes the agent's search across executions, while the deployed policy runs at a
fixed cost per inference. This combines high-frequency control with the generality of frontier agents
(\cref{fig:use-vs-dev}).

A robot-dev agent can be built in many ways: in simulation or on real robots, with controllers or reinforcement learning,
and with different kinds of policies. \cleo is one such agent: it builds the simulation itself and trains a policy on the
demonstrations it generates there.

\section{\texorpdfstring{\cleo}{Cl\'eo}: A Robot-Dev Agent}
\label{sec:pipeline}

\begin{figure}[!htbp]
\centering
\resizebox{\linewidth}{!}{%
\begin{tikzpicture}[
  tag/.style={font=\sffamily\scriptsize, text=white, fill=black, fill opacity=.5, text opacity=1, inner sep=1.6pt,
    rounded corners=1pt, anchor=north west},
  ttl/.style={font=\footnotesize\bfseries, text=ink, anchor=north},
  dsc/.style={font=\scriptsize\sffamily, execute at begin node={\hyphenpenalty=10000\relax}, text=muted, anchor=north,
    text width=3.1cm, align=center},
  stp/.style={-{Stealth[length=4pt]}, line width=.8pt, ink},
  loop/.style={draw=cleo, line width=1.3pt, rounded corners=3pt},
  loophead/.style={loop, -{Stealth[length=5.5pt,width=5pt]}},
]
  \foreach \x/\f/\t in {1.4/v7-real-start/real, 4.8/v7-sim-start/sim, 8.2/teacher-arrows/teacher,
                        11.6/student-poster/student, 15.0/v7-real-policy/real}{
    \begin{scope}
      \clip[rounded corners=4pt] (\x-1.4,-1.05) rectangle (\x+1.4,1.05);
      \node[inner sep=0pt] at (\x,0) {\includegraphics[width=2.8cm,height=2.1cm]{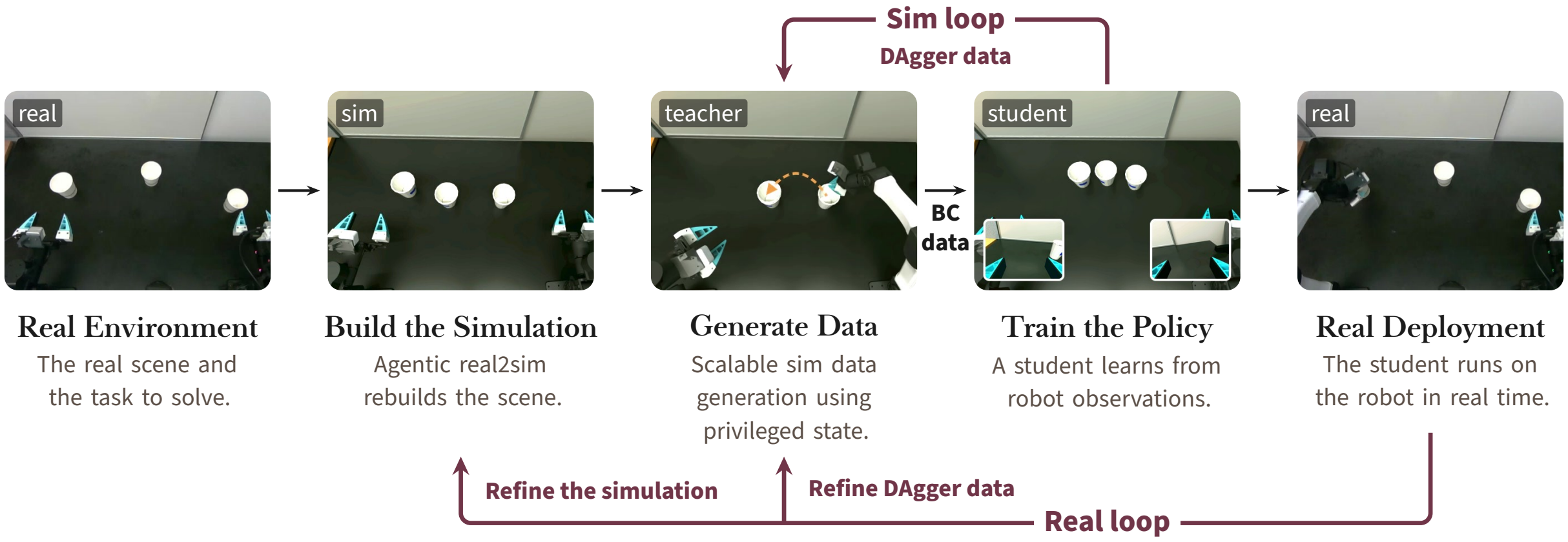}};
    \end{scope}
    \node[tag] at (\x-1.32,0.97) {\t};
  }
  \foreach \a/\b in {2.88/3.32, 6.28/6.72, 9.68/10.12, 13.08/13.52}{\draw[stp] (\a,0) -- (\b,0);}
  \node[font=\scriptsize\sffamily\bfseries, text=ink, align=center, anchor=north, inner sep=1pt] at (9.9,-0.1) {BC\\[-1pt]data};
  \node[ttl] at (1.4,-1.17) {Real Environment};
  \node[ttl] at (4.8,-1.17) {Build the Simulation};
  \node[ttl] at (8.2,-1.17) {Generate Data};
  \node[ttl] at (11.6,-1.17) {Train the Policy};
  \node[ttl] at (15.0,-1.17) {Real Deployment};
  \node[dsc] at (1.4,-1.6) {The real scene and the task to solve.};
  \node[dsc] at (4.8,-1.6) {Agentic real2sim rebuilds the scene.};
  \node[dsc] at (8.2,-1.6) {Scalable sim data generation using privileged state.};
  \node[dsc] at (11.6,-1.6) {A student learns from robot observations.};
  \node[dsc] at (15.0,-1.6) {The student runs on the robot in real time.};
  \draw[loophead] (11.6,1.12) -- (11.6,1.8) -- (8.2,1.8) -- (8.2,1.14);
  \node[font=\small\sffamily\bfseries, text=cleo, fill=white, inner sep=3pt] at (9.9,1.8) {Sim loop};
  \node[font=\scriptsize\sffamily\bfseries, text=cleo] at (9.9,1.4) {DAgger data};
  \draw[loophead] (15.0,-2.55) -- (15.0,-3.5) -- (4.8,-3.5) -- (4.8,-2.8);
  \draw[loophead] (8.2,-3.5) -- (8.2,-2.8);
  \node[font=\small\sffamily\bfseries, text=cleo, fill=white, inner sep=3pt] at (11.6,-3.5) {Real loop};
  \node[font=\scriptsize\sffamily\bfseries, text=cleo, anchor=west] at (4.92,-3.15) {Refine the simulation};
  \node[font=\scriptsize\sffamily\bfseries, text=cleo, anchor=west] at (8.32,-3.15) {Refine DAgger data};
\end{tikzpicture}}
\caption{\cleo starts from a real environment, rebuilds it in simulation, generates behavior cloning (BC) data there with
a teacher, trains a student on it, and deploys the student on the real robot. In the sim loop, the student's failures in
simulation go back to the teacher as DAgger data. In the real loop, real rollouts lead it to refine the simulation and the
DAgger data, and train again. \cleo repeats both loops over multiple rounds.}
\label{fig:pipeline}
\end{figure}

Given a real-world task, \cleo builds a simulation, develops a teacher in it, trains a student policy on the teacher's
demonstrations, and deploys the student on the real robot (\cref{fig:pipeline}). A frontier coding agent, such as
GPT-6 Astra~\citep{openai2026astra} or Claude Opus 5.5~\citep{anthropic2026opus}, carries out this process.

\subsection{Build the Simulation and Data}
\label{sec:build-sim}
From a single observation of the real scene, \cleo rebuilds it in simulation with agentic real2sim. There, an agent can
read privileged state, pause, and run many trials. This makes a robot-use agent much stronger: with privileged state,
Astra's pickup success in simulation rises from 65.7\% to 100\% (\cref{fig:pickup-success}). \cleo uses these advantages
to generate training data with \textbf{zero task-specific human demos}. Depending on the task, it writes controllers or
runs reinforcement learning. When a trial fails, it inspects the simulator state, revises its approach, and retries
until the fix holds across many cases.

\subsection{Train the Policy}
\label{sec:train-policy}
The student learns from robot observations alone. We post-train \pizf~\citep{black2025pi05} to map camera images and
robot state to joint actions. The policy is fast enough for real-time control and transfers from simulation to the real
robot. We also train Qwen3.6-35B-A3B~\citep{qwen2026qwen36} as a policy that outputs NAT-style~\citep{jawaid2026nat}
action tokens, at about 83\,ms per action chunk on an RTX~5090. \cleo also supports decision-making: a fine-tuned
Qwen3.8-27B~\citep{qwen2026qwen38} chooses the next skill.

\subsection{The Iterative Loops}
\label{sec:loops}
\cleo finds where the policy fails, makes a fix, and retrains. The sim loop needs no real robot, so it can run many
times before each deployment. The real loop starts from real-robot rollouts.

\paragraph{Refine DAgger data}
\cleo finds where the student fails and lets the teacher take over from those states in simulation. The corrections
become new training data. ENPIRE~\citep{xiao2026enpire} runs a similar loop on real robots.\looseness=-1

\paragraph{Refine the simulation}
Real rollouts show what the simulation missed. When real cups landed outside the simulated range, \cleo widened the
range.

\subsection{Real Deployment}
\label{sec:deploy}
The final policy runs on the real robot in real time, with the agent out of the control loop. It takes about 45\,ms
per inference on our RTX~5090. The decision model runs asynchronously on a separate RTX~5090, at about 140\,ms per
decision. It talks to the policy in language: it picks the next skill and sends it to the policy as a text instruction.

\begin{figure}[!htbp]
\centering
\begin{tikzpicture}[
  box/.style={draw=ink, line width=1pt, rounded corners=5pt, text width=4.7cm, minimum height=2.05cm,
    align=flush left, inner sep=8pt},
]
  \node[box, dashed] (d) at (0,0) {{\large\bfseries Decision Policy}\\[3pt]
    Qwen3.8-27B\\[2pt]{\scriptsize\sffamily\color{muted}inference latency $\sim$140\,ms}};
  \node[box, fill=paper] (s) at (8.9,0) {{\large\bfseries System 1 Policy}\\[3pt]
    \pizf or Qwen3.6-35B-A3B\\[2pt]{\scriptsize\sffamily\color{muted}inference latency $\sim$45\,ms / $\sim$83\,ms}};
  \draw[-{Stealth[length=6pt]}, line width=1pt, ink] (d.east) --
    node[above, font=\footnotesize\sffamily, text=ink]{skill instruction}
    node[below, font=\footnotesize\sffamily\itshape, text=muted]{language, async} (s.west);
\end{tikzpicture}
\caption{The decision policy can change the active skill while the System~1 policy keeps producing joint actions.}
\label{fig:runtime}
\end{figure}
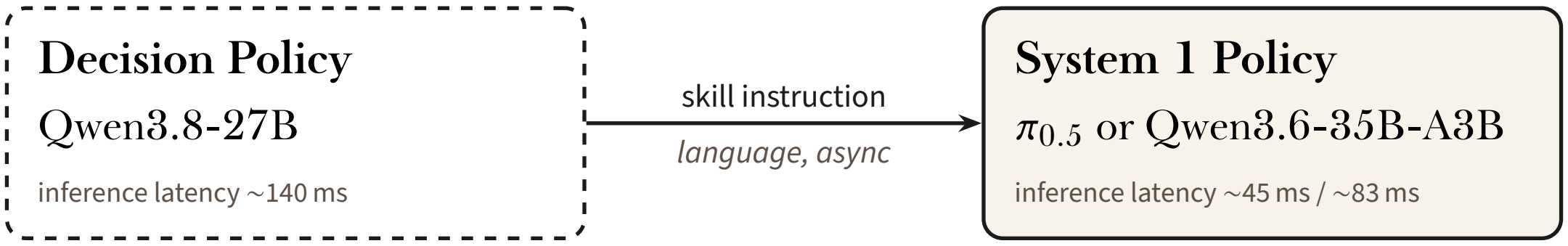

\paragraph{How the decision model and the System~1 policy work together}
From the camera images, the decision policy decides whether to continue the current skill, request a fresh action
prediction, return home, or give the System~1 policy a new skill instruction. Meanwhile, the System~1 policy keeps
controlling the robot (\cref{fig:runtime}).

\FloatBarrier
\section{Results on the Real Robot}
\label{sec:results}

\begin{tcolorbox}[enhanced,colback=white,colframe=rule,boxrule=.6pt,arc=2pt,left=8pt,right=8pt,top=5pt,bottom=5pt,
  fontupper=\small\sffamily\color{muted}]
All demos run autonomously with policies from \cleo: the post-trained \pizf~\citep{black2025pi05} and
Qwen3.8-27B~\citep{qwen2026qwen38} models. Playback is at real-time (1$\times$) speed, with slow-motion replays labeled.
In the figures below, each row shows frames of one video, evenly spaced in time from left to right; every video is
at \href{\blogurl}{cleo.blog} (\playicon\ links).
\end{tcolorbox}

\subsection{Pickup and Pick-and-Place}
\label{sec:pickup}
\begin{figure}[!htbp]
\centering
\demorow{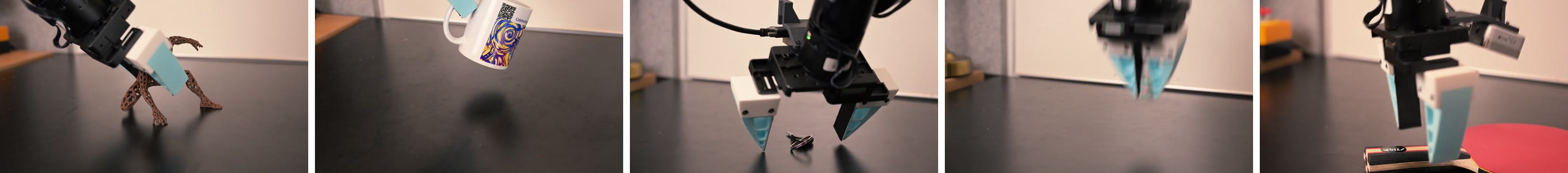}{Diverse object pickup.}{pickup}\demogap
\demorow{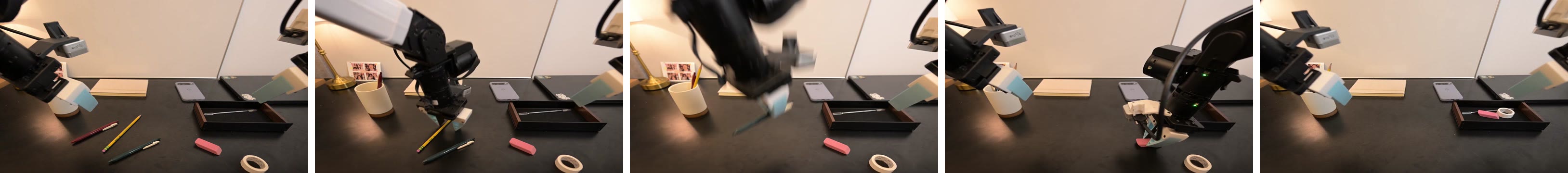}{Desk cleanup.}{pickup}\demogap
\demorow{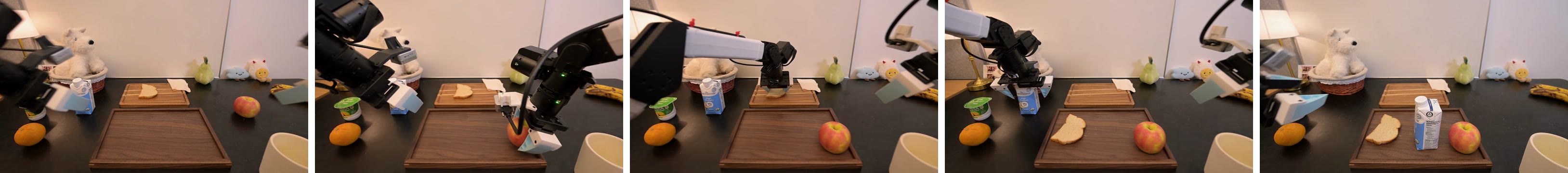}{Preparing a breakfast tray.}{pickup}
\caption{Pickup and pick-and-place. All objects were unseen during training.}
\label{fig:pickup-demos}
\end{figure}

We start with pickup and pick-and-place, two skills that generalize across objects. All objects shown in the demos below
were unseen during training (\cref{fig:pickup-demos}).

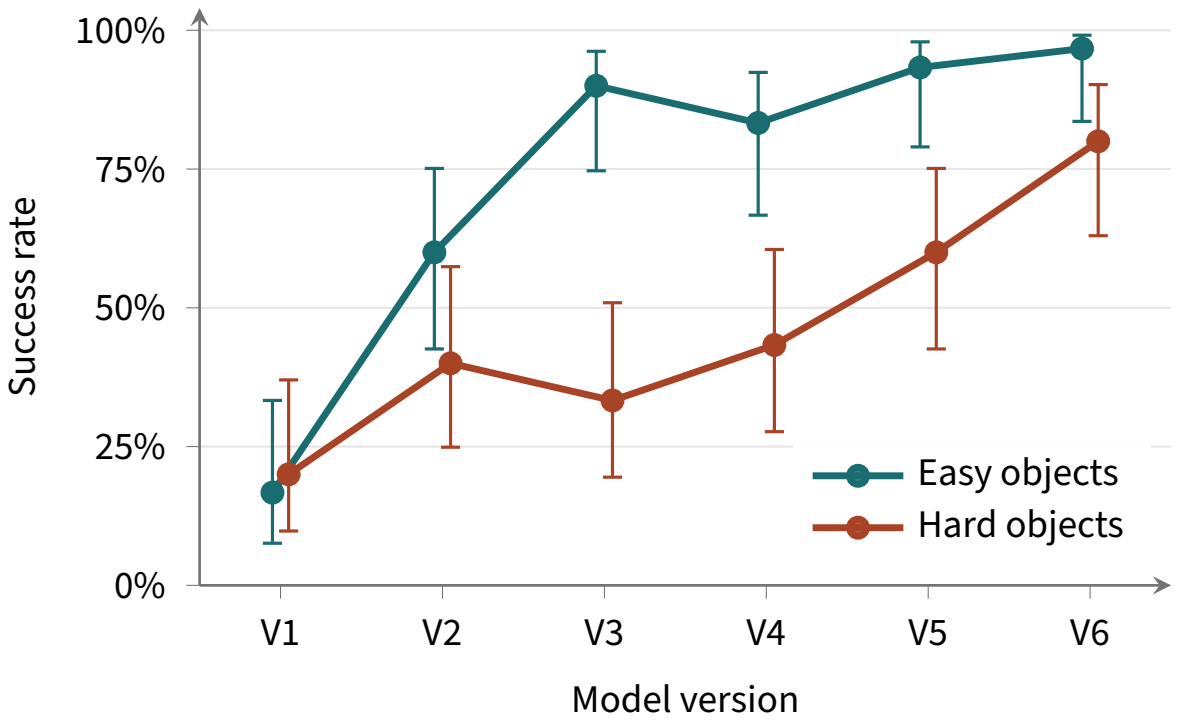
\begin{figure}[!htbp]
\centering
\begin{subfigure}[t]{0.485\linewidth}
\begin{tikzpicture}
\begin{axis}[cleochart, pct, xmin=-0.5, xmax=6.5, xtick={0,...,6},
  xticklabels={Base\\model,V1,V2,V3,V4,V5,V6}, xticklabel style={align=center}, xlabel={Model version}]
  \fill[refc, opacity=.12] (axis cs:-0.5,54.0) rectangle (axis cs:6.5,75.8);
  \fill[cleo, opacity=.14] (axis cs:-0.5,94.8) rectangle (axis cs:6.5,100);
  \addplot[simc, line width=1.3pt, mark=*, mark size=1.6pt] coordinates
    {(-0.07,0) (0.93,14.3) (1.93,77.1) (2.93,88.6) (3.93,88.6) (4.93,82.9) (5.93,94.3)};
  \addlegendentry{Simulation}
  \addplot[realc, line width=1.3pt, mark=*, mark size=1.6pt] coordinates
    {(0.07,0) (1.07,18.3) (2.07,50.0) (3.07,61.7) (4.07,63.3) (5.07,76.7) (6.07,88.3)};
  \addlegendentry{Real robot}
  \addplot[refc, dashed, line width=.9pt, domain=-0.5:6.5, samples=2] {65.7};
  \addlegendentry{Astra (sim)}
  \addplot[cleo, dashed, line width=.9pt, domain=-0.5:6.5, samples=2] {100};
  \addlegendentry{Astra + privileged state (sim)}
  \wh{simc}{-0.07}{0}{5.2}   \wh{simc}{0.93}{7.9}{24.3}  \wh{simc}{1.93}{66.1}{85.4} \wh{simc}{2.93}{79.0}{94.1}
  \wh{simc}{3.93}{79.0}{94.1} \wh{simc}{4.93}{72.4}{89.9} \wh{simc}{5.93}{86.2}{97.8}
  \wh{realc}{0.07}{0}{6.0}    \wh{realc}{1.07}{10.6}{29.9} \wh{realc}{2.07}{37.7}{62.3} \wh{realc}{3.07}{49.0}{72.9}
  \wh{realc}{4.07}{50.7}{74.4} \wh{realc}{5.07}{64.6}{85.6} \wh{realc}{6.07}{77.8}{94.2}
\end{axis}
\end{tikzpicture}
\caption[Pickup success rate]{\textbf{Pickup success rate.} Success of each policy version in simulation (70 trials)
and on the real robot (60 trials, with different objects). Astra, controlling the robot directly in simulation,
succeeds 65.7\% of the time, and 100\% when given privileged simulator state. Error bars and shaded bands show 95\%
confidence intervals.}
\label{fig:pickup-success}
\end{subfigure}\hfill
\begin{subfigure}[t]{0.485\linewidth}
\begin{tikzpicture}
\begin{axis}[cleochart, ymode=log, ymin=0.1, ymax=200, ytick={0.1,1,10,100}, yticklabels={0.1,1,10,100},
  xmin=0.5, xmax=6.5, xtick={1,...,6}, xticklabels={V1,V2,V3,V4,V5,V6}, xlabel={Model version},
  ylabel={Inference time (s)}, legend style={at={(0.03,0.52)}, anchor=west}]
  \fill[refc, opacity=.12] (axis cs:0.5,47.9) rectangle (axis cs:6.5,109.0);
  \addplot[simc, line width=1.3pt, mark=*, mark size=1.6pt] coordinates
    {(1,0.61) (2,0.40) (3,0.33) (4,0.34) (5,0.32) (6,0.34)};
  \addlegendentry{VLA (RTX 5090)}
  \addplot[refc, dashed, line width=.9pt, domain=0.5:6.5, samples=2] {74.2};
  \addlegendentry{Astra (ultrafast, RoboCurve harness)}
  \wh{simc}{1}{0.53}{0.68} \wh{simc}{2}{0.35}{0.44} \wh{simc}{3}{0.29}{0.36}
  \wh{simc}{4}{0.31}{0.38} \wh{simc}{5}{0.30}{0.35} \wh{simc}{6}{0.31}{0.37}
  \draw[{Stealth[length=4pt]}-{Stealth[length=4pt]}, line width=.8pt, ink] (axis cs:5.5,0.5) -- (axis cs:5.5,42)
    node[midway, right, font=\scriptsize\sffamily\bfseries, text=ink] {\textasciitilde 200\texttimes};
\end{axis}
\end{tikzpicture}
\caption[Inference time per successful pickup]{\textbf{Model inference time on successful simulated pickups.} Total
model inference time per successful pickup in simulation (log scale). The VLA needs about 0.3\,s (25\,ms per call);
Astra needs 74\,s on average. Error bars and the shaded band show 95\% confidence intervals.}
\label{fig:pickup-latency}
\end{subfigure}
\caption{How pickup improved over time.}
\label{fig:pickup-eval}
\end{figure}

\paragraph{How pickup improved over time}
As \cleo refined the pickup policy over self-improvement loops, success improved in simulation and on the real robot.
The sim-to-real gap narrowed over the last few checkpoints (\cref{fig:pickup-eval}). \Cref{fig:pickup-details} breaks
the real-robot results down by object difficulty and shows pickup in simulation with a Qwen3.6-35B-A3B policy.

\begin{figure}[!htbp]
\centering
\begin{subfigure}[t]{0.485\linewidth}
\begin{tikzpicture}
\begin{axis}[cleochart, pct, xmin=0.5, xmax=6.5, xtick={1,...,6}, xticklabels={V1,V2,V3,V4,V5,V6},
  xlabel={Model version}]
  \addplot[simc, line width=1.3pt, mark=*, mark size=1.6pt] coordinates
    {(0.95,16.7) (1.95,60.0) (2.95,90.0) (3.95,83.3) (4.95,93.3) (5.95,96.7)};
  \addlegendentry{Easy objects}
  \addplot[realc, line width=1.3pt, mark=*, mark size=1.6pt] coordinates
    {(1.05,20.0) (2.05,40.0) (3.05,33.3) (4.05,43.3) (5.05,60.0) (6.05,80.0)};
  \addlegendentry{Hard objects}
  \wh{simc}{0.95}{7.3}{33.6}  \wh{simc}{1.95}{42.3}{75.4} \wh{simc}{2.95}{74.4}{96.5}
  \wh{simc}{3.95}{66.4}{92.7} \wh{simc}{4.95}{78.7}{98.2} \wh{simc}{5.95}{83.3}{99.4}
  \wh{realc}{1.05}{9.5}{37.3}  \wh{realc}{2.05}{24.6}{57.7} \wh{realc}{3.05}{19.2}{51.2}
  \wh{realc}{4.05}{27.4}{60.8} \wh{realc}{5.05}{42.3}{75.4} \wh{realc}{6.05}{62.7}{90.5}
\end{axis}
\end{tikzpicture}
\caption[Real-robot pickup by object difficulty]{\textbf{Real-robot pickup success by object difficulty.} Error bars
show 95\% Wilson confidence intervals from 30 trials per group and checkpoint (3 objects $\times$ 10 trials). Easy
objects are the white squishy toy, dongle, and ping-pong paddle. Hard objects are keys, bracelet, and pliers.}
\label{fig:pickup-difficulty}
\end{subfigure}\hfill
\begin{subfigure}[t]{0.485\linewidth}
\begin{tikzpicture}
\begin{axis}[cleochart, pct, xmin=-0.4, xmax=4.4, xtick={0,...,4}, xticklabels={Base\\model,V1,V2,V3,V4},
  xticklabel style={align=center}, xlabel={Model version}, legend style={at={(0.03,0.97)}, anchor=north west}]
  \fill[refc, opacity=.12] (axis cs:-0.4,54.0) rectangle (axis cs:4.4,75.8);
  \addplot[simc, line width=1.3pt, mark=*, mark size=1.6pt] coordinates {(0,0) (1,25.7) (2,31.4) (3,64.3) (4,84.3)};
  \addlegendentry{Qwen3.6-35B-A3B + NAT (sim)}
  \addplot[refc, dashed, line width=.9pt, domain=-0.4:4.4, samples=2] {65.7};
  \addlegendentry{Astra (sim, RoboCurve harness)}
  \wh{simc}{0}{0}{5.2} \wh{simc}{1}{16.9}{37.0} \wh{simc}{2}{21.8}{43.0} \wh{simc}{3}{52.6}{74.5}
  \wh{simc}{4}{74.0}{91.0}
\end{axis}
\end{tikzpicture}
\caption[Qwen3.6 + NAT pickup success]{\textbf{Qwen3.6-35B-A3B + NAT pickup success (sim).} Pickup success in
simulation (70 trials per version) for Qwen3.6-35B-A3B~\citep{qwen2026qwen36}, fine-tuned to output
NAT-style~\citep{jawaid2026nat} action tokens. By V4 it succeeds 84.3\% of the time, above Astra controlling the
robot directly (65.7\%). Error bars and the shaded band show 95\% confidence intervals.}
\label{fig:pickup-qwen}
\end{subfigure}
\caption{More pickup details.}
\label{fig:pickup-details}
\end{figure}

\FloatBarrier
\subsection{Reactive Skills}
\label{sec:reactive}
\begin{figure}[!htbp]
\centering
\demorow{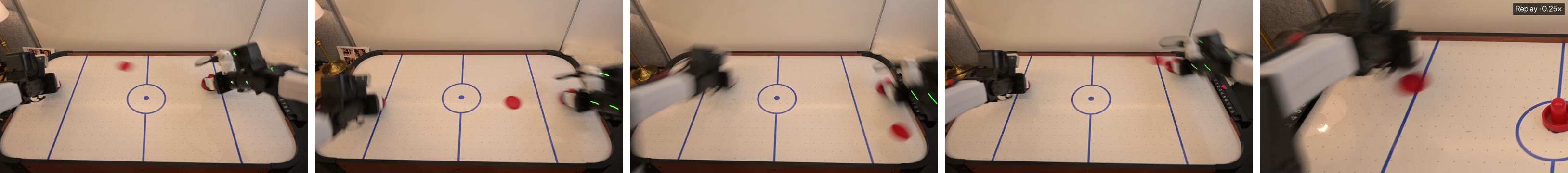}{Two robot arms rally in air hockey (with 0.25$\times$ replays from the shot to the goal).}{reactive}\demogap
\demorow{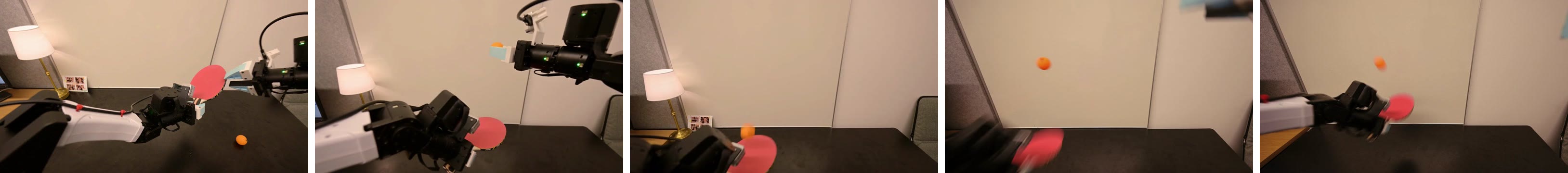}{Ping-pong paddle and ball pickup, then juggling.}{reactive}
\caption{Reactive skills.}
\label{fig:reactive}
\end{figure}

Beyond simple pick-and-place, we turn to something more reactive. In air hockey and ping-pong, the robot has to track a
moving puck or ball and react in time to hit it (\cref{fig:reactive}).

\FloatBarrier
\subsection{Precision Manipulation}
\label{sec:precision}
\begin{figure}[!htbp]
\centering
\serieslabel{Tool-bit series}
\demorow{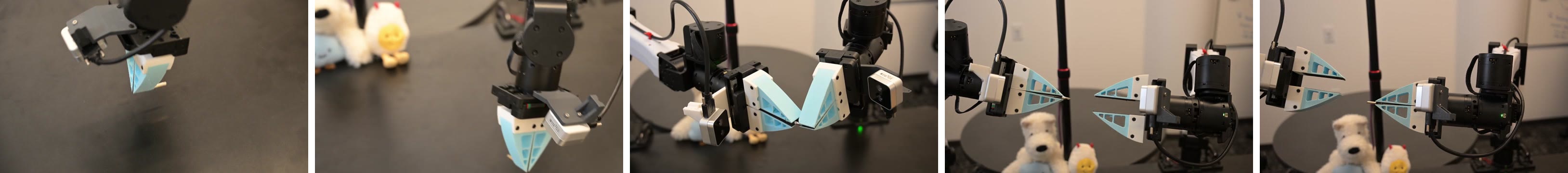}{Bit pickup and handover between grippers.}{precision}\demogap
\demorow{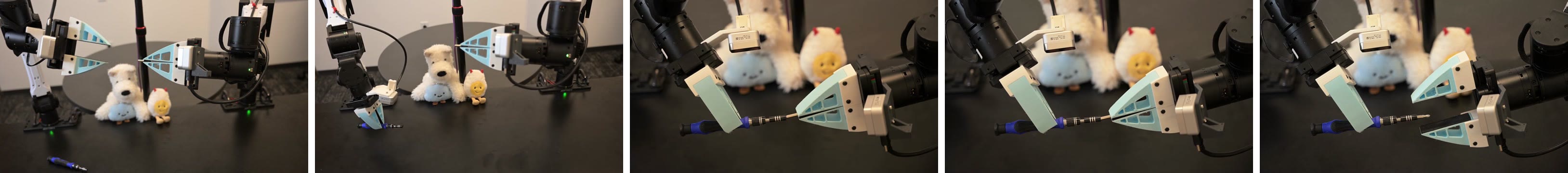}{Picking up the tool handle, then aligning and inserting a pin.}{precision}\demogap
\serieslabel{Flashlight series}
\demorow{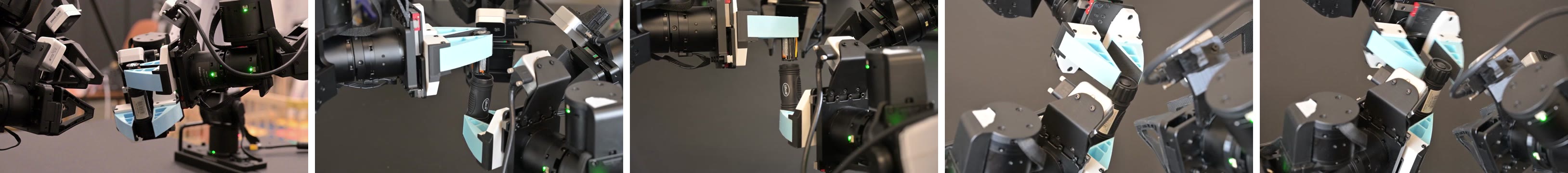}{Picking up and inserting the battery and cap.}{precision}\demogap
\demorow{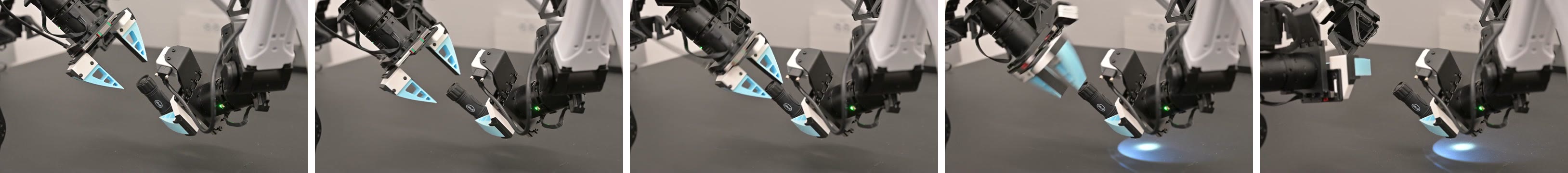}{Twisting the flashlight cap until the light switches on.}{precision}
\caption{Precision manipulation.}
\label{fig:precision}
\end{figure}

Beyond reacting quickly, many tasks need millimeter precision. In the tool-bit series, the robot hands a small bit from
one gripper to the other, then picks up a tool handle to align and insert a pin. In the flashlight series, it puts the
battery and cap into a flashlight, then twists the cap until the light switches on (\cref{fig:precision}).

\FloatBarrier
\subsection{Forceful Manipulation}
\label{sec:forceful}
\begin{figure}[!htbp]
\centering
\demorow{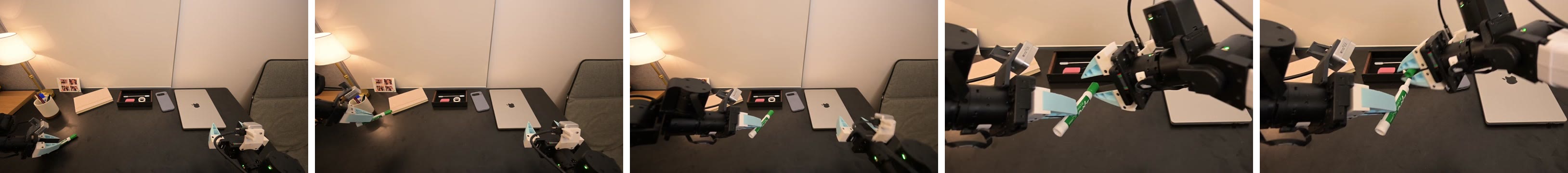}{Uncapping a marker.}{forceful}\demogap
\demorow{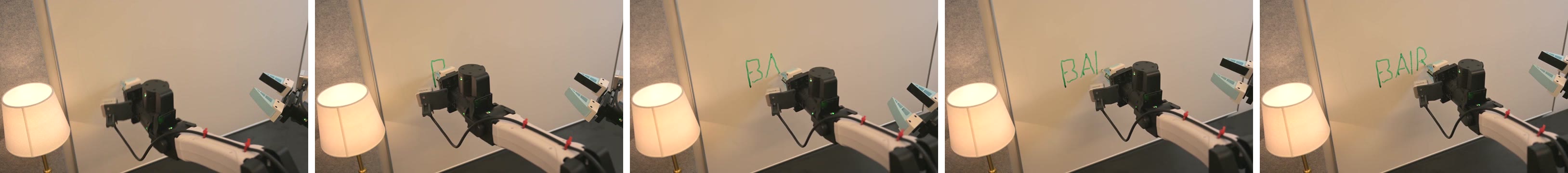}{Writing ``BAIR'' on a whiteboard.}{forceful}\demogap
\demorow{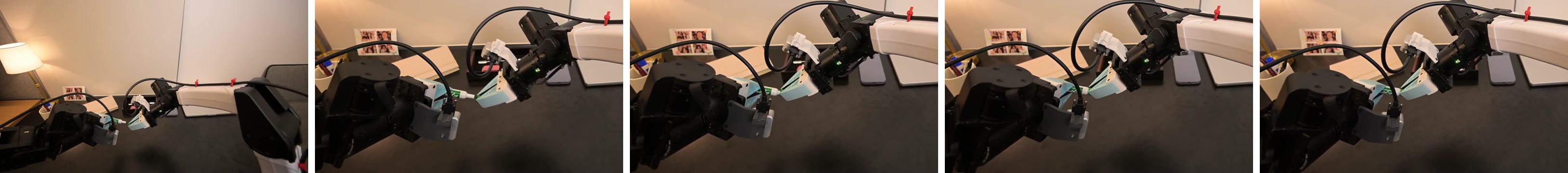}{Capping a marker.}{forceful}\demogap
\demorow{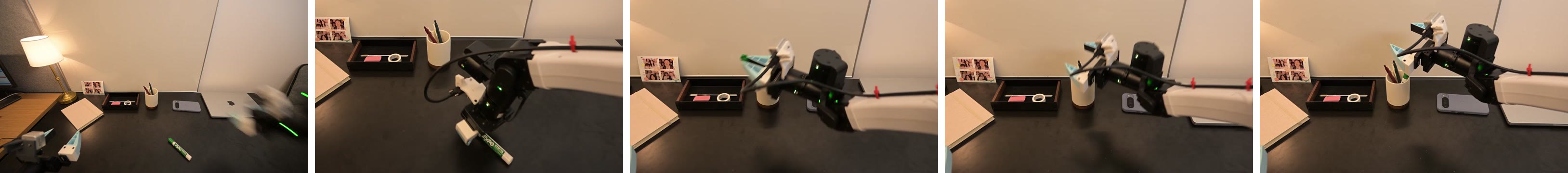}{Tossing a pen into a cup.}{forceful}
\caption{Forceful manipulation.}
\label{fig:forceful}
\end{figure}

Other tasks need the right amount of force. The robot pulls the cap off a marker, pushes it back on firmly, keeps the
marker pressed to a whiteboard while writing ``BAIR'', and tosses a pen into a cup (\cref{fig:forceful}).

\FloatBarrier
\subsection{Six-Arm Coordination}
\label{sec:six-arm}
\begin{figure}[!htbp]
\centering
\demorow{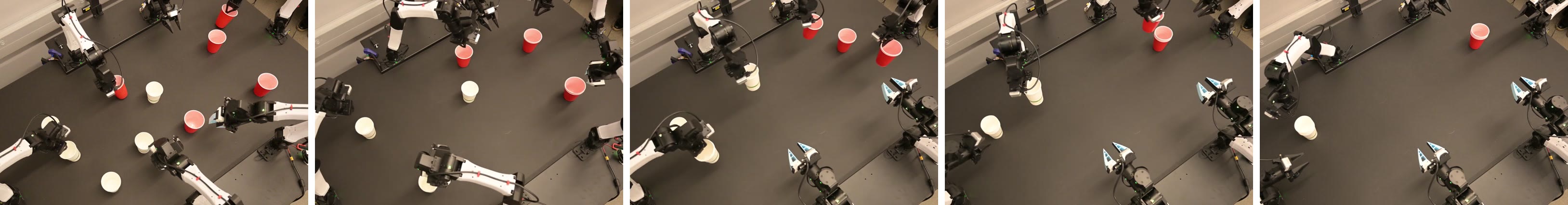}{Sorting and stacking cups in a shared workspace.}{six-arm}\demogap
\demorow{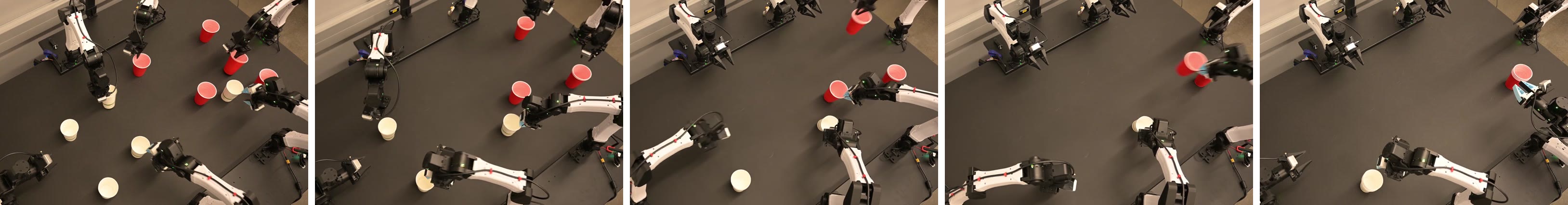}{Sorting and stacking cups from a different starting layout.}{six-arm}
\caption{Six-arm coordination.}
\label{fig:six-arm}
\end{figure}

Robot-dev agents can also provide demonstrations that are hard to get from humans. This robot has six arms, too many for
people to teleoperate together. \cleo still generates demonstrations for it, and the six arms sort and stack cups
around a shared table without colliding (\cref{fig:six-arm}).

\FloatBarrier
\section{Limitations}
\label{sec:limitations}
While robot-dev agents show promise, our experiments with \cleo reveal key remaining challenges.

\begin{figure}[!htbp]
\centering
\demorow{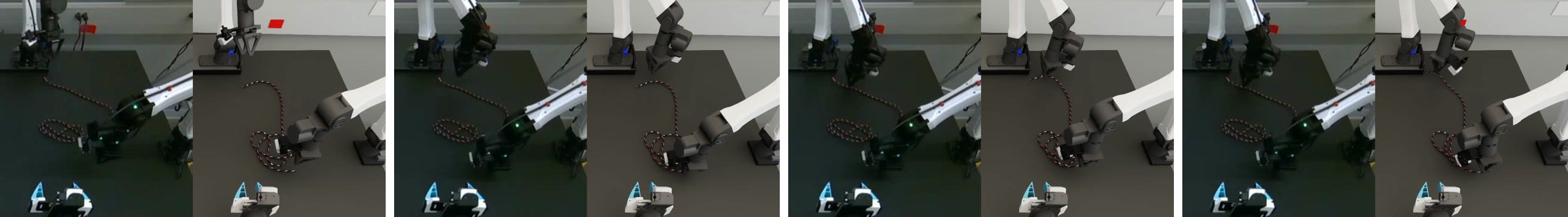}{Rope: the same plan on the real robot (left half) and in simulation (right half); the real recording
ends at 14\,s.}{limitations}\demogap
\demorow{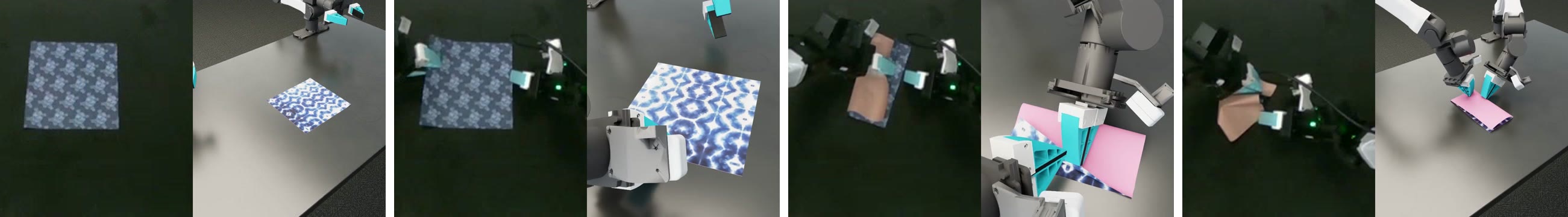}{Paper: an adjusted replay on the real robot (left half) and simulation with grasp assist (right
half), 2$\times$ speed.}{limitations}
\caption{Complex objects are hard to simulate.}
\label{fig:limit-sim}
\end{figure}

\paragraph{Complex objects are hard to simulate}
Rope and paper deform in ways that are hard to model accurately, so a policy that works in simulation may not transfer
to the real robot (\cref{fig:limit-sim}).

\begin{figure}[!htbp]
\centering
\demorow{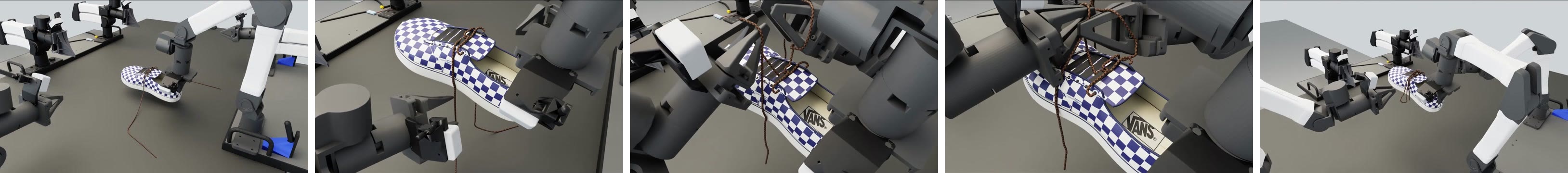}{Tying a shoelace in simulation (2$\times$ speed), with a reference video~\citep{zhao2024aloha} and
guidance from human instructions.}{limitations}\demogap
\demorow{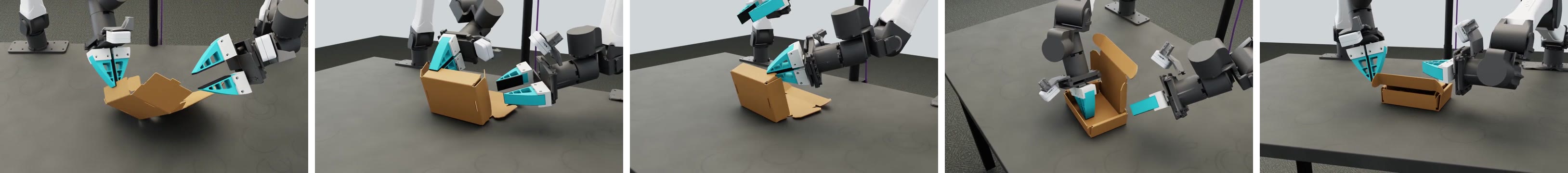}{Folding a box in simulation (2$\times$ speed), with a reference video~\citep{allshire2026abc} and
guidance from human instructions.}{limitations}
\caption{Complex tasks are hard to solve zero-shot.}
\label{fig:limit-zeroshot}
\end{figure}

\paragraph{Complex tasks are hard to solve zero-shot}
For tasks such as tying a shoelace~\citep{zhao2024aloha} or folding a box~\citep{allshire2026abc}, an agent cannot yet
write a working policy zero-shot, even in simulation. It needs video examples in context or human guidance on how to do
the task (\cref{fig:limit-zeroshot}).

\FloatBarrier
\section{The Era of Robot-Dev Agents}
\label{sec:outlook}
Robot-dev agents will be autonomous full-stack robot policy developers. They develop policies that run in real time with
the agent out of the control loop, so the robot doesn't need to wait for the agent to reason. They also keep the
generality of frontier models: the same agent can generalize to new tasks by developing a new stack for each one. They
also make better use of the capabilities of frontier models. A coding agent can solve tasks more effectively in
simulation than on a real robot: it has access to privileged state, can pause and inspect trials, and can run many
attempts in parallel. This allows it to generate successful demonstrations quickly and at scale, even for tasks where
real-world rollouts have low success rates.\looseness=-1

What happens as frontier models get even stronger? They will power better agentic systems. For robot-dev agents, this
could mean that the full robotics development stack gets better. For example, it could mean better simulation: agents
could model harder objects and contacts, such as rope and paper, so tasks that are out of reach today become possible.
It could mean better code as policy in simulation: agents could write teachers that solve more dexterous tasks, solve
them faster, and generate data at a larger scale. Agents could even design better policy architectures, for example by
learning to design action policies for the real world on their own.\looseness=-1

We believe robot-dev agents are the new path for frontier models to finally reach the physical world.

\FloatBarrier
\subsection*{About the Name}
\cleo takes its name from Agn\`es Varda's \emph{Cl\'eo from 5 to 7}~\citep{varda1962cleo}, a film that unfolds in
\emph{near real time}---ninety minutes of screen time for ninety minutes in Paris---as Cl\'eo moves from passively
waiting and being watched to becoming an agent on her own terms, taking off her wig and heading out into Paris alone.
Our robots make the same turn: instead of passively imitating human teleoperators, coding agents explore simulation and
generate their own demonstrations at their own pace. On the real robot, the distilled policy leaves the rehearsal room
behind and moves at 1$\times$ speed---real time, no speed-up, no pause cuts.\looseness=-1

\subsection*{Acknowledgments}
We thank Letian Fu, Sergey Levine, and Jitendra Malik for helpful discussion. We thank Yen-Jen Wang, Justin Yu,
Justin Kerr, Hongsuk Choi, Samarth Mahapatra, and Zhaoyang Lv for their help with the hardware setup. This project is supported in
part by BAIR Commons Industry Alliance Sponsors.

{\small
\bibliographystyle{unsrtnat}
\bibliography{references}
}

\end{document}